\documentclass[letterpaper, 10 pt, journal, twoside]{ieeetran}
\usepackage{xcolor}
\usepackage{cite}
 
\usepackage{amsmath,amsfonts}
\usepackage{amssymb}
\usepackage{mathtools}
\usepackage{dsfont}

\usepackage{textcomp}
\usepackage{stfloats}
\usepackage{url}
\usepackage{siunitx}
\usepackage{amsthm}
\usepackage{verbatim}
\usepackage{multirow}

\usepackage{graphicx}
\usepackage[caption=false,font=normalsize,labelfont=sf,textfont=sf]{subfig}
\usepackage{makecell}
\usepackage{booktabs}
\usepackage{array}

\usepackage{algorithm}
\usepackage[noend]{algpseudocode}

\usepackage{balance}

\usepackage{mysymbol}
\usepackage{hyperref}
\def\BibTeX{{\rm B\kern-.05em{\sc i\kern-.025em b}\kern-.08em
    T\kern-.1667em\lower.7ex\hbox{E}\kern-.125emX}}
\usepackage{balance}

\newtheorem{theorem}{Theorem}[section]

\newtheorem{lemma}[theorem]{Lemma}

\newtheorem{remark}[theorem]{Remark}
\newtheorem{problem}[theorem]{Problem}
\newtheorem{proposition}[theorem]{Proposition}

\begin{document}
\title{Safe Multi-Robot Planning under Motion Uncertainty \\with a Team-wide Risk Budget}
\ifdefined\iflatexml\else\expandafter\newif\csname iflatexml\endcsname\fi

\iflatexml
\author{
\IEEEauthorblockN{David Smith Sundarsingh}
\IEEEauthorblockA{Department of Electrical and Systems Engineering\\
Washington University in St. Louis, MO 63108, USA\\
d.s.sundarsingh@wustl.edu}
\and
\IEEEauthorblockN{Venkatraman Renganathan}
\IEEEauthorblockA{Department of Artificial Intelligence\\
Indian Institute of Technology Hyderabad, Kandi, Telangana 502284, India\\
venkatraman@ai.iith.ac.in}
\and
\IEEEauthorblockN{Yiannis Kantaros}
\IEEEauthorblockA{Department of Electrical and Systems Engineering\\
Washington University in St. Louis, MO 63108, USA\\
ioannisk@wustl.edu}
\thanks{This work was supported by the ARL grant DCIST CRA W911NF-17-2-0181, NSF CAREER award CNS \#2340417, and the NSF award CCF \#2403758.}
}
\else
\author{
David Smith Sundarsingh$^1$, Venkatraman Renganathan$^2$, and Yiannis Kantaros$^1$%
\thanks{Manuscript created \today; This work was supported by the ARL grant DCIST CRA W911NF-17-2-0181, NSF CAREER award CNS \#2340417, and the NSF award CCF \#2403758.}%
\thanks{$^1$D. S. Sundarsingh and Y. Kantaros are with the Department of Electrical and Systems Engineering, Washington University in St. Louis, MO 63108, USA. Email: \{d.s.sundarsingh,ioannisk\}@wustl.edu.}%
\thanks{$^2$V. Renganathan is with the Department of Artificial Intelligence, Indian Institute of Technology Hyderabad, Kandi, Telangana, India 502284. Email: venkatraman@ai.iith.ac.in.}%
}
\fi


\maketitle
\begin{abstract}
{This paper considers multi-robot navigation in known environments where robots follow linear dynamics subject to additive Gaussian noise. We develop a planner that computes state-feedback policies satisfying a team-wide chance constraint on collisions, boundary violations, and failure to reach a goal, with the total risk bounded by a user-specified budget. The planner decomposes this budget into upper bounds on individual failure modes and iteratively reallocates them as it refines the team plan, across robots based on team state and along each robot’s trajectory. A returned team plan satisfies the overall probabilistic guarantee. Comparative simulations show that, under the same budget, adaptive allocation enables our planner to compute feasible plans in cases where fixed per-step risk allocation does not. Hardware experiments with aerial robots evaluate robustness to model and noise mismatch.}
\end{abstract}
\section{Introduction}

\IEEEPARstart{M}{ulti-robot} {motion planning seeks trajectories that drive a robot team to goal regions while avoiding obstacles and inter-agent collisions. In practice, process disturbances and actuation errors render these trajectories uncertain, giving rise to collision and goal-failure risk. 
Since one robot's plan affects the risk faced by nearby robots, the team must coordinate trajectories so that the team failure probability does not exceed a user-specified threshold.}

{This paper considers multi-robot motion planning in known environments with static obstacles, where robots follow linear dynamics subject to additive Gaussian noise. 
We seek dynamically feasible plans satisfying a team-wide chance constraint: the probability that any robot collides with an obstacle or another robot, leaves the environment, or fails to reach its goal region is at most a user-specified budget $\Delta$. Enforcing it directly requires planning over the robots' joint state distributions across the horizon, which is computationally prohibitive. We instead bound the probability of each failure mode by a \emph{risk contribution}; the sum of these contributions upper-bounds the team-failure probability.
The contributions depend on the state distributions propagated along the robot plans and they change when the plans change. We develop a two-stage iterative planner that designs team plans while allocating risk across robots and time. At each iteration, Stage I generates a risk-aware candidate plan for each robot against the other robots' current plans, yielding one candidate team plan per robot.
Stage~II selects the candidate team plan that most reduces the team-risk bound. Thus, robots in open regions can adopt more conservative paths, freeing budget for robots that must traverse cluttered, shared regions. Any returned team plan with risk bound at most $\Delta$ satisfies the original chance constraint under the stated assumptions.}

\textbf{Related Works}
\textit{(i) Deterministic Multi-Robot Planning} has been studied in 
\cite{deterministic2,deterministic3,deterministic4,jiang2020cooperative,verbari2019multi,token,kantaros2016global,yan2026advancing,li2021message}; these works do not account for motion uncertainty and, therefore, do not provide associated probabilistic guarantees on team safety.
Our planner is inspired by the token-passing of \cite{token}, an online, decentralized scheme without a fixed replanning order, in which the robot whose replanning most reduces its own deterministic cost updates its plan. We instead accept the candidate team plan that most reduces the team's risk bound, and plan offline over the full horizon, since the shared budget couples all robots' risk contributions across time.

\textit{(ii) Uncertainty-aware single-robot planners}  have been developed in \cite{single1,single3,venkat,single4,single5,single6,single7,single8, luders_2014}. Applying these methods to a multi-robot setting by treating the team as a single system requires planning in a joint belief space whose dimension grows with the number of robots, and therefore quickly becomes computationally prohibitive. Contrarily, applying such planners independently provides no way to share a single risk budget across robots and time. 

\textit{(iii) Uncertainty-aware multi-robot planning} approaches differ in how they handle motion uncertainty.
\cite{bounded} uses user-defined spatial and temporal safety margins, which are not derived from a probabilistic model and therefore does not bound team failure.
Approaches based on prespecified local risk bounds include \cite{RLDecentral} and \cite{CCMRGauss}. \cite{RLDecentral} proposes an online decentralized framework in which a distributionally robust safety filter modifies RL-generated reference trajectories to satisfy prespecified robot--obstacle, robot--robot, and boundary-exit risk bounds for each robot and time step. \cite{CCMRGauss} performs offline planning under Gaussian motion and measurement uncertainty, combining a sampling-based belief-space planner with a high-level constraint-tree search to resolve robot--robot conflicts. It constrains each robot's collision probability at every time step to be at most $1-p_{\mathrm{safe}}$ and requires its goal-reaching probability to be at least $p_{\mathrm{safe}}$. Although it distributes the per-step collision allowance among individual interactions, its per-step safety threshold $p_{\mathrm{safe}}$ must be selected before planning. Neither of these methods reallocates unused risk across robots and time from a common team-wide budget. Finally, \cite{mira} considers finite-horizon multi-agent control under Gaussian disturbances and optimizes the allocation of a single risk budget across agents' individual state constraints. However, it assumes that agents
are not coupled through state constraints and requires convex state constraints. Hence, it does not accommodate inter-agent interactions or nonconvex obstacle-avoidance constraints considered here. Our method iteratively redistributes plan-dependent risk contributions from a single team-wide budget while accounting for obstacles, boundary exit, inter-agent collisions, and terminal goal failure. We compare against \cite{CCMRGauss} to evaluate the benefit of this risk redistribution.

\textbf{Contributions:}{(i) We formulate a multi-robot planning problem with a single team-wide risk budget and derive a conservative decomposition into obstacle-collision, boundary-exit, inter-agent collision, and goal-failure
risk contributions. (ii) We develop a planner that iteratively constructs team plans while allocating these risk contributions across robots and time, and analyze its computational complexity under parallel planning. (iii) We show that any feasible team plan returned by the proposed planner satisfies the original team-wide chance constraint. (iv) Through comparative simulations, we show that adaptive risk allocation finds feasible plans in high-noise settings where approaches based on pre-specified per-step risk bounds are overly restrictive, and that our decomposed planning approach computes feasible plans faster than related methods. (v) We provide hardware experiments to assess robustness to model and distribution mismatch. 
(vi) We also release our software implementation in
\href{https://github.com/kantaroslab/RiAS}{\textcolor{blue}{Code}}.
}

\section{Problem Formulation}\label{sec:problem}
\subsection{Multi-Robot System \& Environment Model}
Consider a team of $R>0$ robots indexed by
$\mathcal{R}:=\{1,\ldots,R\}$, operating in an environment
$\Omega\subseteq\mathbb{R}^d$, where $d\in\{2,3\}$.
{The environment contains $M\in\mathbb{N}$ static obstacles $O_i\subset\Omega$, collected in the set $\mathcal{O}=\{O_1,\ldots,O_M\}$.}
{Each robot $j$ is modeled as discrete-time linear stochastic system:}
\begin{align}\label{equ:sysv6}
\mathbf{x}_{t+1}^j=\mathbf{A}\mathbf{x}_t^j+\mathbf{B}\mathbf{u}_t^j+\mathbf{w}_t^j,
\end{align}where $\mathbf{x}_t^j\in\mathcal{X}^j\subset\mathbb{R}^n$ is the state of the robot $j\in\mathcal{R}$ at time $t$, $\mathcal{X}^j$ is the operating state space of robot $j$, and $\mathbf{u}_t^j\in\mathbb{R}^m$ is its input while $\mathbf{A}\in\mathbb{R}^{n\times n}$ and $\mathbf{B}\in\mathbb{R}^{n\times m}$ are the dynamics and input matrices respectively.
The process noise $\mathbf{w}_t^j\in\mathbb{R}^n$ is a zero-mean Gaussian random vector, $\mathbf{w}_t^j\sim\mathcal{N}(0,\mathbf{\Sigma}_w)$, with known covariance $\mathbf{\Sigma}_w\succeq0$, independent across robots and time steps and of the initial states. 
The initial state $\mathbf{x}_0^j$ also follows a similar uncertainty model; $\mathbf{x}_0^j\sim\mathcal{N}(\hat{\mathbf{x}}_0^j,\mathbf{\Sigma}_{\mathbf{x}_0^j})$ with known mean $\mathbf{\hat{x}}_0^j\in\mathcal{X}^j$ and covariance $\mathbf{\Sigma}_{\mathbf{x}_0^j}\succeq0$. 

{Let $\Psi:\mathcal{X}^j\rightarrow\mathbb{R}^d$ be a linear
position-selection map that extracts the position of the robot from $\mathbf{x}_t^j$, and $B_\epsilon(\mathbf p) \subset \mathbb{R}^{d}$ denote the closed ball
of radius $\epsilon>0$ centered at $\mathbf p\in\mathbb{R}^d$. The time-varying free space of robot $j$ at time $t$ is 
\begin{align}\label{equ:freeSpacev6}
    \Omega_t^{j,\text{free}}:=
    \left(\Omega\setminus\mathcal{O}\right)
    \setminus\bigcup_{l\in\mathcal{R}\setminus\{j\}}
    B_\epsilon\big(\Psi(\mathbf{x}_t^l)\big).
\end{align}
This set contains the positions in $\Omega$ that avoid all static obstacles and remain at least $\epsilon$ away from every other robot; we use the same separation distance $\epsilon$ for all robot pairs.}

\subsection{Robot State Update}
%
{We consider a time-varying affine state-feedback policy
$\pi_t^j:\mathcal{X}^j\rightarrow\mathbb{R}^m$ for each robot $j$} where the control input at $t$ is:
\begin{align}\label{equ:controlInputv6}
\mathbf{u}_t^j=\pi_t^j(\mathbf{x}_t^j):=\mathbf{K}_t^j\mathbf{x}_t^j+\mathbf{g}_t^j,
\end{align}where $\mathbf{K}_t^j\in\mathbb{R}^{m\times n}$ denotes the feedback gain matrix and $\mathbf{g}_t^j\in\mathbb{R}^m$. {Since $\mathbf{u}_t^j$ is an affine function of state $\mathbf{x}_t^j$, we have $\mathbf{x}_t^j\sim\mathcal{N}\left(\hat{\mathbf{x}}_t^j,\mathbf{\Sigma}_{\mathbf{x}_t^j}\right)$, $\forall t\geq0$, with mean and covariance evolving as}
\begin{align}
    \hat{\mathbf{x}}_{t+1}^j
    &=
    (\mathbf{A}+\mathbf{B}\mathbf{K}_t^j)\hat{\mathbf{x}}_t^j + \mathbf{B}\mathbf{g}_t^j,\label{equ:meanUpdatev6}\\
    \mathbf{\Sigma}_{\mathbf{x}_{t+1}^j}&=(\mathbf{A}+\mathbf{B}\mathbf{K}_t^j)\mathbf{\Sigma}_{\mathbf{x}_t^j}(\mathbf{A}+\mathbf{B}\mathbf{K}_t^j)^\top+\mathbf{\Sigma}_w.\label{equ:covUpdatev6}
\end{align}

\subsection{Problem Formulation}
{For each robot $j\in\mathcal{R}$, our goal is to compute a policy sequence $\pi^j:=(\pi_0^j,\ldots,\pi_{H^j-1}^j)$ of the form \eqref{equ:controlInputv6}, where $H^j$ denotes the planning horizon, that keeps robot $j$ in
$\Omega_t^{j,\text{free}}$ for all $t\in\{0,\ldots,H^j\}$ and guides it to its goal region $\Omega^{j,\text{goal}}\subseteq\Omega$. We define the terminal goal-safe set as}
%
\begin{align}\label{equ:finalFreeSpacev6}
\Omega_{H^j}^{j,\text{free}}:=\Bigg(\Big(\Omega\setminus\mathcal{O}\Big)\setminus\bigcup_{l\in\mathcal{R}_\setminus\{j\}}B_\epsilon\big(\Psi(\mathbf{x}_{H^j}^l)\big)\Bigg)\cap\Omega^{j,\text{goal}},
\end{align}
which is the portion of the goal region that is not occupied by the obstacles $O_i\in\mathcal{O}$ and the other robots' $\epsilon$-ball. The solution must ensure robot $j\in\mathcal{R}$ reaches $\Omega^{j,\text{goal}}$ when no robot $l\in\mathcal{R}\setminus\{j\}$ has its $\epsilon$-ball fully covering it. 
Formally, the problem this paper addresses can be stated as follows. 
\begin{problem}\label{prob:originalProb}
    Given a set of robots $\mathcal{R}$, where each robot $j\in\mathcal{R}$ has a goal region $\Omega^{j,\text{goal}}\subset\Omega$, initial state $\mathbf{x}_0^j\sim\mathcal{N}(\hat{\mathbf{x}}_0^j,\mathbf{\Sigma}_{\mathbf{x}_0^j})$ and system dynamics \eqref{equ:sysv6}, and a user-specified total risk budget $\Delta\in(0,0.5]$, we aim to find {planning horizons $\{H^j\}_{j\in\mathcal R}$} and feedback control policy sequences {$\Pi=\{\pi^j\}_{j\in\mathcal{R}}$} 
    that solves the planning problem,
    \begin{subequations}\label{equ:originalProb}
        \begin{align}
            \min_{\Pi, {\{H^j\}_{j\in\mathcal R}}}&\sum_{j\in\mathcal{R}}\Bigg[\sum_{t=1}^{H^j}\bigg[\Big\lVert\mathbb{E}\big(\mathbf{x}_t^j\big)-\mathbb{E}\big(\mathbf{x}_{t-1}^j\big)\Big\rVert+\lambda\delta_t^j\bigg]\Bigg],\label{equ:mainObjectivev6}\\
            \text{subject to }&\eqref{equ:sysv6},\mathbf{x}_0^j\sim\mathcal{N}(\hat{\mathbf{x}}_0^j,\mathbf{\Sigma}_{\mathbf{x}_0^j}),\mathbf{w}_t^j\sim\mathcal{N}(0,\mathbf{\Sigma}_w),\forall j\in\mathcal{R},\label{equ:systemParametersv6}\\
            &\mathbb{P}\Bigg[\bigvee_{j\in\mathcal{R}}\bigvee_{t=0}^{H^j}\Big[\Psi(\mathbf{x}_t^j)\not\in\Omega_t^{j,\text{free}}\Big]\Bigg]\leq\Delta,\label{equ:mainConstraintOriginalv6}
        \end{align}
    \end{subequations} where $\delta_t^j=\mathbb{P}(\Psi(\mathbf{x}_t^j)\notin \Omega_t^{j,\text{free}})$ is the probability of free-space violation by robot $j$ at time $t\in\{1,\ldots,H^j\}$, and {$\lambda>0$} is a weighting parameter.
\end{problem}


{The objective in \eqref{equ:mainObjectivev6} trades off expected trajectory cost and cumulative risk of free-space violation, represented by $\delta_t^j$, across all robots and planning time steps; $\lambda>0$ sets their relative importance. The free spaces are defined by \eqref{equ:freeSpacev6} for $t<H^j$ and by \eqref{equ:finalFreeSpacev6} for $t=H^j$. The constraints in \eqref{equ:systemParametersv6} specify the robot dynamics and the initial-state and process-noise distributions. Constraint
\eqref{equ:mainConstraintOriginalv6} bounds by $\Delta$ the
probability that any robot $j$ collides with an obstacle or another robot, leaves the environment, or fails to reach its goal region at $t=H^j$.}

\section{{Team-Wide Chance-Constraint Decomposition}}

Solving Problem~\ref{prob:originalProb} requires reasoning over the joint belief space of all robots, i.e., the space of every robot's state distribution, under a joint chance constraint that couples them. Since the dimension of this space grows with the number of robots, centralized planning becomes computationally challenging. Therefore, Section~\ref{sec:decomp} decomposes the joint free-space constraint into component-wise chance constraints, which Section~\ref{sec:reform} uses to derive a conservative reformulation: its feasible solutions are feasible for Problem~\ref{prob:originalProb}. This enables the more scalable planner of Section~\ref{sec:method}.
\vspace{-0.2cm}
\subsection{Decomposition of Free-space Constraint}\label{sec:decomp}
{Based on \eqref{equ:freeSpacev6} and \eqref{equ:finalFreeSpacev6}, free-space violation for robot $j$ at time $t$ consists of collision with an obstacle, leaving $\Omega$, violation of an inter-agent separation constraint, or, at time $H^j$, failure to reach its goal region. We bound these events by:}
\begin{align}
    \mathbb{P}&(\Psi(\mathbf{x}_t^j)\in O_i)\leq\alpha_{ijt},\label{equ:alphav1}\\
    \mathbb{P}&(\Psi(\mathbf{x}_t^j)\not\in\Omega)\leq\beta_{jt},\label{equ:betav1}\\
    \mathbb{P}&(\Psi(\mathbf{x}_t^j)\in B_{\epsilon}(\Psi(\mathbf{x}_t^l)))\leq\gamma_{ljt}\label{equ:gammav1}\\
    \mathbb{P}&(\Psi(\mathbf{x}_{H^j}^j)\not\in\Omega^{j,\text{goal}})\leq\zeta_j\label{equ:zetav1}.
\end{align}

Here, $\alpha_{ijt}$, $\beta_{jt}$, $\gamma_{ljt}$, and $\zeta_j$ bound, respectively, the probabilities that robot $j$ at time $t$ collides with obstacle $O_i$, leaves the environment $\Omega$, lies inside the $\epsilon$-ball centered on robot $l$'s position, and fails to reach its goal region at time $H^j$. 
{Applying the union bound over these events yields the
following lemma, proved in Appendix~\ref{appendix:proofLemma}.}

\begin{lemma}\label{lemma:mainv1}
    If $\alpha_{ijt}$, $\beta_{jt}$, $\gamma_{ljt}$, and $\zeta_j$ are as shown in \eqref{equ:alphav1}, \eqref{equ:betav1}, \eqref{equ:gammav1}, and \eqref{equ:zetav1} respectively, $\forall O_i\in\mathcal{O}$, $\forall j\in\mathcal{R}$, $\forall l\in \mathcal{R}\setminus\{j\}$, and $\forall t\geq0$, and there exists robot state distribution sequences 
    $\{\mathbf{x}_{0:H^j}^j\}_{j\in\mathcal{R}}$ such that
    \begin{subequations}\label{equ:splitDelta}
    \begin{align}\label{equ:splitDelta}
    \sum_{j\in\mathcal{R}}\Bigg(\sum_{t=0}^{H^j}&\hat{\delta}_t^j+\zeta_j\Bigg)\leq\Delta,\text{ where}\\
        &\hat{\delta}_t^j=\sum_{i=1}^M\alpha_{ijt}+\beta_{jt}+\sum_{l\in \mathcal{R}\setminus\{j\}}\gamma_{ljt}\label{equ:deltaHat},
    \end{align}
    \end{subequations} then $\eqref{equ:mainConstraintOriginalv6}$ holds.
\end{lemma}

\vspace{-0.2cm}
\subsection{{Decomposed Planning Reformulation}}
\label{sec:reform}
We now reformulate Problem \ref{prob:originalProb}. Let $\boldsymbol{\alpha}:=\{\alpha_{ijt}\mid i\in\{1,\ldots,M\},j\in\mathcal{R},t\in[0,H^j]\}$, $\boldsymbol{\beta}:=\{\beta_{jt}\mid j\in\mathcal{R},t\in[0,H^j]\}$, $\boldsymbol{\gamma}:=\{\gamma_{ljt}\mid l\in \mathcal{R}\setminus\{j\},j\in\mathcal{R},t\in[0,H^j]\}$, and $\boldsymbol{\zeta}=\{\zeta_j|j\in\mathcal{R}\}$.

\begin{problem}\label{prob:reformulatev1}
Under the setting of Problem \ref{prob:originalProb}, we aim to find {planning horizons $\{H^j\}_{j\in\mathcal{R}}$}, a set of feedback control policy sequences $\Pi$, and sets $\boldsymbol{\alpha}$, $\boldsymbol{\beta}$,
$\boldsymbol{\gamma}$, {and $\boldsymbol{\zeta}$ that solve}
    \begin{subequations}\label{equ:reformulatev2}
        \begin{align}         
\min_{\substack{\boldsymbol{\alpha},\boldsymbol{\beta},\boldsymbol{\gamma},\boldsymbol{\zeta}\\ \Pi,{\{H^j\}_{j\in\mathcal{R}}}}}\sum_{j\in\mathcal{R}}\Bigg[&\sum_{t=1}^{H^j}\bigg[\Big\lVert\mathbb{E}\big(\mathbf{x}_t^j\big)-\mathbb{E}\big(\mathbf{x}_{t-1}^j\big)\Big\rVert+\lambda\hat{\delta}_t^j\Big]+\lambda\zeta_j\Bigg],\label{equ:reformulateObjv1}\\
            \text{subject to }&\eqref{equ:sysv6},\mathbf{x}_0^j\sim\mathcal{N}(\hat{\mathbf{x}}_0^j,\mathbf{\Sigma}_{\mathbf{x}_0^j}),\mathbf{w}_t^j\sim\mathcal{N}(0,\mathbf{\Sigma}_w),\nonumber\\&\forall j\in\mathcal{R},\\
            &\eqref{equ:alphav1},\eqref{equ:betav1},\eqref{equ:gammav1},\eqref{equ:zetav1},\\
            \sum_{j\in\mathcal{R}}\Bigg(\sum_{t=0}^{H^j}&\hat{\delta}_t^j+\zeta_j\Bigg)\leq\Delta.\label{equ:mainConstraintReformulate}
        \end{align}
    \end{subequations}
\end{problem}
{Here, $\hat{\delta}_t^j$, defined in \eqref{equ:deltaHat}, upper-bounds the obstacle, boundary, and inter-agent violation risk of $j\in\ccalR$ at time $t$, while $\zeta_j$, defined in \eqref{equ:zetav1}, upper-bounds the terminal goal-failure risk of $j\in\ccalR$. By Lemma \ref{lemma:mainv1}, constraint
\eqref{equ:mainConstraintReformulate} is sufficient for satisfying the joint chance constraint \eqref{equ:mainConstraintOriginalv6}.}

\section{{Two-Stage Iterative Multi-Robot Planner}}\label{sec:method}
In this section, we present the offline planner for Problem \ref{prob:reformulatev1} (Sec. \ref{sec:offlinePlan}), its local planner (Sec. \ref{sec:localPlanner}), and the online execution of the resulting robot plans (Sec. \ref{sec:online}).
\vspace{-0.1cm}
\subsection{Offline Two-Stage Iterative Planning and Risk Allocation}\label{sec:offlinePlan}
Algorithm \ref{algo:Overall} solves Problem \ref{prob:reformulatev1} offline iteratively in two stages. In Stage~I, each robot generates a candidate plan while the plans of the other robots are held fixed from the previous iteration $k$; these local problems do not enforce the budget constraint \eqref{equ:mainConstraintReformulate}. In Stage~II, the algorithm accepts the single-robot replacement that most reduces the joint risk, provided the reduction is strict. The algorithm returns the team plan once it satisfies \eqref{equ:mainConstraintReformulate}, or reports failure according to the termination conditions described below.
The two stages and the termination rules are given below, and the complexity analysis of the planner is in Appendix \ref{appendix:complexity}.

\textbf{Stage I (Candidate Generation [Alg. \ref{algo:Overall}, Lines \ref{algo:forPlannerK}-\ref{algo:computeJDelta}]):} Let $\mathcal{P}_{(k)}=\{p_{(k)}^j\}_{j\in\mathcal{R}}$ denote the team plan accepted at iteration $k\geq0$, where each robot's plan
\begin{align}\label{equ:robotPlanJ}
    p_{(k)}^j=(v_1^j,\ldots,v_t^j,\ldots,v_{H^j}^j)
\end{align}
is a sequence of states 
of the form
\begin{align}\label{equ:nodet}
    v_t^j=[\hat{\mathbf{x}}_t^j,\mathbf{\Sigma}_t^j,\mathbf{g}_{t-1}^j,\mathbf{K}_{t-1}^j,\hat{\delta}_t^j],
\end{align}where $(\hat{\mathbf{x}}_t^j,\mathbf{\Sigma}_t^j)$ is the propagated state distribution, $(\mathbf{g}_{t-1}^j,\mathbf{K}_{t-1}^j)$ are the parameters of the policy applied from time $t-1$ to $t$, and $\hat{\delta}_t^j$ is the risk contribution of robot $j$ at time $t$ given by \eqref{equ:deltaHat}. The terminal state also stores the goal-failure risk $\zeta_j$
\begin{align}\label{equ:nodeH}
    v_{H^j}^j=[\hat{\mathbf{x}}_{H^j}^j,\mathbf{\Sigma}_{H^j}^j,\mathbf{g}_{{H^j}-1}^j,\mathbf{K}_{{H^j}-1}^j,\hat{\delta}_{H^j}^j,\zeta_j].
\end{align}
At iteration $k+1$, each robot $j$  generates plans $p_{(k+1)}^j$ with $\texttt{LocalPlanner}$ (Sec. \ref{sec:localPlanner}), and replaces $p_{(k)}^j$ in $\mathcal{P}_{(k)}$ with the new plan $p_{(k+1)}^j$, thereby yielding the candidate team plan $\mathcal{P}_{(k+1)}^j=(\mathcal{P}_{(k)}\setminus\{p_{(k)}^j\})\cup\{p_{(k+1)}^j\}$ [Alg. \ref{algo:Overall}, Lines \ref{algo:iterationLocalPlanner}-\ref{algo:genJPathSet}]. $\texttt{LocalPlanner}$ generates $p_{(k+1)}^j$ by solving:
\begin{subequations}\label{equ:loopLocalProblem}
    \begin{align}
        \min_{\pi^j,H^j}&\Bigg(\sum_{t=1}^{H^j}\bigg[\Big[\lVert\mathbb{E}(\mathbf{x}_t^j)-\mathbb{E}(\mathbf{x}_{t-1}^j)\rVert\Big]+\lambda\hat{\delta}_t^j\bigg]+\lambda\zeta_j\Bigg)\label{equ:localObj},\\
        \text{subject to }&\eqref{equ:sysv6},\eqref{equ:meanUpdatev6},\eqref{equ:covUpdatev6},\\
        &\mathbf{x}_0^j\sim\mathcal{N}(\hat{\mathbf{x}}_0^j,\mathbf{\Sigma}_{\mathbf{x}_0^j}),\mathbf{w}_t^j\sim\mathcal{N}(0,\mathbf{\Sigma}_w),\\
        &\Psi(\hat{\mathbf{x}}_t^j)\in\Omega_t^{j,\text{free}},\forall t\in\{1,\ldots,H_j\},\label{equ:localConstraintd}
    \end{align}
\end{subequations}where $\Omega_{H^j}^{j,\text{free}}$ is as given in \eqref{equ:finalFreeSpacev6}, $\pi^j=(\pi_0^j,\ldots,\pi_{H^j-1}^j)$ is a sequence of policies of the form \eqref{equ:controlInputv6}, and $\Omega_t^{j,\text{free}}$ is constructed from the other robots' plans in $\mathcal{P}_{(k)}$. Unlike \eqref{equ:reformulatev2}, \eqref{equ:loopLocalProblem} does not treat $\boldsymbol{\alpha}$, $\boldsymbol{\beta}$, $\boldsymbol{\gamma}$, and $\boldsymbol{\zeta}$ as design variables: $\texttt{LocalPlanner}$ sets each bound in \eqref{equ:alphav1}-\eqref{equ:zetav1} equal to the corresponding probability, computed from the propagated state distribution (Sec. \ref{sec:localPlanner}). 
The risk of the candidate team plan is
\begin{align}\label{equ:Risk}
    \texttt{Risk}(\mathcal{P}_{(k+1)}^j)=\sum_{\hat{j}\in\mathcal{R}}\Big(\sum_{t=0}^{H^{\hat{j}}}\hat{\delta}_t^{\hat{j}}+\zeta_{\hat{j}}\Big),
\end{align}where $\hat{\delta}_t^{\hat{j}}$ is recomputed for every $\hat{j}\neq j$, since its inter-agent term $\gamma_{j\hat{j}t}$ depends on the new plan $p_{(k+1)}^j$.
Note that \eqref{equ:Risk} is the left hand side of \eqref{equ:mainConstraintReformulate} [Alg. \ref{algo:Overall}, Line \ref{algo:computeJDelta}]; we will use $\rho_{(k+1)}^j$ to represent the risk of the team plan $\mathcal{P}_{(k+1)}^j$.

\textbf{Initialization [Alg. \ref{algo:Overall}, Lines \ref{algo:initFor}-\ref{algo:initRisk}]:} At $k=0$, $\texttt{LocalPlanner}$ plans for each robot independently, forming $\mathcal{P}_{(0)}$ [Alg. \ref{algo:Overall}, Lines \ref{algo:initFor}-\ref{algo:zeroIterationPathSet}]. Since the other robots' plans are not yet available, the free space in \eqref{equ:localConstraintd} omits the balls $B_\epsilon(\Psi(\mathbf{x}_t^l))$, $l\in\mathcal{R}\setminus\{j\}$, and $\hat{\delta}_t^j$ is computed without the inter-agent terms $\gamma_{ljt}$. 
Once all initial plans are available, $\texttt{InitialRisk}$ recomputes each $\hat{\delta}_t^j$ in $\mathcal{P}_{(0)}$ to include the $\gamma_{ljt}$ terms, evaluated against the other robots' initial plans.
It then computes the joint risk $\rho_{(0)}$ as in \eqref{equ:Risk} [Alg. \ref{algo:Overall}, Line \ref{algo:initRisk}].


\begin{algorithm}[t]
\footnotesize
\caption{Multi-Agent Risk Aware Path Planning}\label{algo:Overall}
\begin{algorithmic}[1]
\State \textbf{Input}: $\Omega$, $\{\mathbf{x}_0^j\}_{j\in\mathcal{R}}$, $\{\Omega^{j,\text{goal}}\}_{j\in\mathcal{R}}$, $\Delta$, $N_{\text{retry}}$, $K_{\text{max}}$, $n_{\text{plan}}$.\label{algo:input}
\For{$j\in\mathcal{R}$}\label{algo:initFor}
\State $p_{(0)}^j\leftarrow\texttt{LocalPlanner}(\emptyset,\Omega,\mathbf{x}_0^j,\Omega^{j,\text{goal}},n_{\text{plan}})$ \label{algo:initialLocalPlanner} 
\EndFor
\State $\mathcal{P}_{(0)}\leftarrow\{p_{(0)}^j\}_{j\in\mathcal{R}}$\label{algo:zeroIterationPathSet}
\State $\mathcal{P}_{(0)},\rho_{(0)}\leftarrow\texttt{InitialRisk}(\mathcal{P}_{(0)})$\label{algo:initRisk}
\State $k\leftarrow0$\label{algo:initK}
\State $\texttt{flag}\leftarrow0$
\While{$\rho_{(k)}>\Delta$ \textbf{and} $k\leq K_{\text{max}}$}\label{algo:mainWhile}
\If{$\texttt{flag}>N_{\text{retry}}$}
\State Report failure and end \label{algo:reportFailure}
\EndIf
\For{$j\in\mathcal{R}$}\label{algo:forPlannerK}
\State $p_{(k+1)}^j\hspace{-0.1em}\leftarrow\texttt{LocalPlanner}(\mathcal{P}_{(k)}\setminus\{p^j_{(k)}\},\Omega, \mathbf{x}_0^j,\Omega^{j,\text{goal}},n_{\text{plan}})$\label{algo:iterationLocalPlanner}
\State $\mathcal{P}_{(k+1)}^j\leftarrow\Big(\mathcal{P}_{(k)}\setminus\{p_{(k)}^j\}\Big)\cup\{p_{(k+1)}^j\}$\label{algo:genJPathSet}
\State ${\rho}_{(k+1)}^j\leftarrow\texttt{Risk}(\mathcal{P}_{(k+1)}^j)$\label{algo:computeJDelta}
\EndFor
\State $\text{success},j^*\leftarrow\texttt{Replan}(\{{\rho}_{(k+1)}^j\}_{j\in\mathcal{R}},\rho_{(k)})$\label{algo:findBestRobot}
\If{$\neg\text{success}$}\label{algo:ifReducedRisk}
\State $\texttt{flag}\leftarrow \texttt{flag}+1$\label{algo:flagIncrement}
\Else
\State $\texttt{flag}\leftarrow 0$\label{algo:flagReset}
\State $\mathcal{P}_{(k+1)}\leftarrow\mathcal{P}_{(k+1)}^{j^*}$\label{algo:assignBestRobot}
\State $\rho_{(k+1)}\leftarrow\rho_{(k+1)}^{j^*}$\label{algo:assignBestDelta}
\EndIf
\State $k\leftarrow k+1$\label{algo:incrementK}
\EndWhile
\State $N_K\leftarrow k$
\State \textbf{Output}: $\mathcal{P}_{N_K}$\label{algo:output}
\end{algorithmic}
\end{algorithm}
\textbf{Stage~II (Candidate Selection):} Stage~II computes the joint risk reductions
\begin{align}
    R^j=\rho_{(k)}-\rho_{(k+1)}^j,\quad j\in\mathcal{R},
\end{align}where $\rho_{(k)}=\texttt{Risk}(\mathcal{P}_{(k)})$, for all robots $j$. 
Then, it selects $j^*=\arg\max_{j\in\ccalR} R^j$, and sets $\texttt{success}$ to true if and only if $R^{j^*}>0$ [Alg. \ref{algo:Overall}, Line \ref{algo:findBestRobot}]. If $\texttt{success}=\texttt{true}$, the algorithm sets $\mathcal{P}_{(k+1)}\leftarrow\mathcal{P}_{(k+1)}^{j^*}$, and $\rho_{(k+1)}\leftarrow\rho_{(k+1)}^{j^*}$ [Alg. \ref{algo:Overall} Lines \ref{algo:assignBestRobot}-\ref{algo:assignBestDelta}]. While \eqref{equ:mainConstraintReformulate} is violated, this is equivalent to selecting the candidate that most reduces its violation. 

\begin{figure*}[t]
\centering
\includegraphics[width=\linewidth]{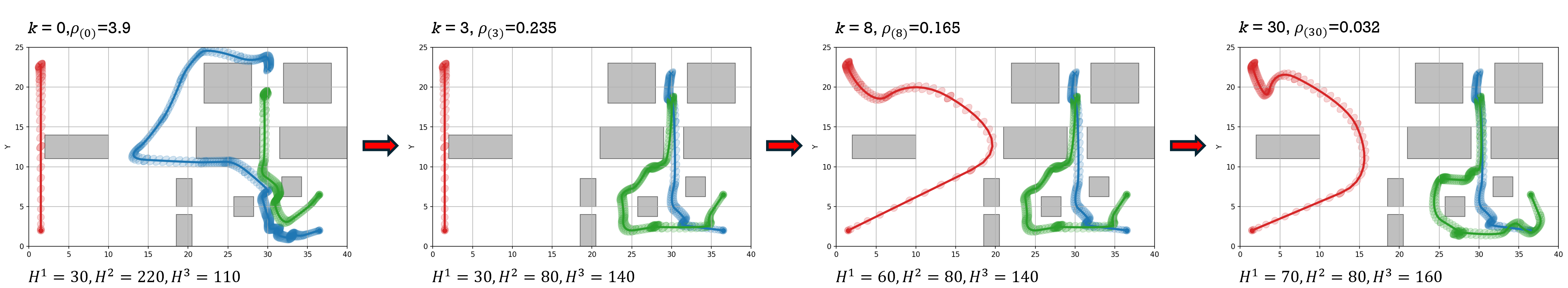}\vspace{-0.2cm}
\caption{
Evolution of the team plan under Algorithm \ref{algo:Overall} for robots~1 (red), 2 (blue), and 3 (green) at $20\%$ occupancy, $\Delta=0.1$, and $m_{\mathrm{noise}}=0.025$. At $k=0$, the robots plan independently: robot~1 passes between an obstacle and the boundary, and robots~2 and 3 cross the cluttered region toward nearby goals, with robot~2 close to several obstacles and the boundary. By $k=3$, accepted updates reroute robots~2 and 3, shortening robot~2's trajectory from $220$ to $80$ steps and moving it away from the boundary. At $k=8$, Stage~II selects robot~1's candidate plan, which yields the largest JRUB reduction: robot~1 takes a longer, more conservative $60$-step trajectory around the obstacle, lowering its risk contributions and freeing budget for the other robots. At termination ($k=30$, JRUB$\leq\Delta$; JRUB is defined later in Section \ref{sec:setup}), robot~3 is also rerouted away from robot~2, reducing their inter-agent risk.}
\vspace{-0.4cm}
\label{fig:iterations}
\end{figure*}

Each accepted update redistributes risk across the team. The accepted team plan $\mathcal{P}_{(k+1)}^{j^*}$ determines the risk contributions $\hat{\delta}_t^j$ and $\zeta_j$ of every robot, but only their sum strictly decreases with every update. A robot in a relatively open region can therefore lower its own risk contributions, for instance, by following a more conservative plan, which leaves more of the budget for robots that must traverse cluttered regions with plans of higher risk contributions; {see Fig. \ref{fig:iterations}.} 

If $\texttt{success}=\texttt{false}$, Stage~I is rerun within iteration $k+1$ to generate new candidates, and the counter $\texttt{flag}$ is incremented [Alg. \ref{algo:Overall}, Line \ref{algo:flagIncrement}]; the algorithm reports failure once $\texttt{flag}$ exceeds $N_{\mathrm{retry}}$ [Alg. \ref{algo:Overall}, Line \ref{algo:reportFailure}]. Retrying helps because $\texttt{LocalPlanner}$
is a sampling-based planner (Sec. \ref{sec:localPlanner}) and, thus, repeated calls with the same inputs can return different plans. {Observe that increasing $\lambda$ in \eqref{equ:localObj} weights the risk more and can help produce risk-reducing candidates.}

\textbf{Termination:} The algorithm terminates when (i) $\texttt{Risk}(\mathcal{P}_{(k)})\leq\Delta$, in which case it returns the feasible team plan $\mathcal{P}_{(N_K)}$, with $N_K=k$ [Alg. \ref{algo:Overall}, Line \ref{algo:mainWhile}]; (ii) $\texttt{flag}$ exceeds $N_{\mathrm{retry}}$, as described above [Alg. \ref{algo:Overall}, Line \ref{algo:reportFailure}]; or (iii) $k$ exceeds $K_{\text{max}}$ [Alg. \ref{algo:Overall}, Line \ref{algo:mainWhile}]. Conditions (ii) and (iii) report failure, and (iii) ensures finite termination even if the joint risk keeps decreasing without falling below $\Delta$.

\vspace{-0.1cm}
\subsection{Sampling-Based Local Planner}\label{sec:localPlanner}
To solve \eqref{equ:loopLocalProblem}, $\texttt{LocalPlanner}$ grows a Rapidly-exploring Random Tree \cite{complexity} over the expected states of robot $j$, given the plans of robots $l\in\mathcal{R}\setminus\{j\}$; each branch of the tree is a plan of the form \eqref{equ:robotPlanJ}. The tree is $\mathcal{T}^j=\{\mathcal{V}^j,\mathcal{E}^j,\texttt{Cost}^j\}$, with node set $\mathcal{V}^j$, directed edges $\mathcal{E}^j\subseteq\mathcal{V}^j\times\mathcal{V}^j$, and cost $\texttt{Cost}^j:\mathcal{V}^j\rightarrow\mathbb{R}$ which evaluates \eqref{equ:localObj} along a tree branch. 

\textit{Tree growth:} The planner grows the tree for $n_{\text{plan}}$ iterations, each of which attempts to add one node.
At each iteration, the planner samples a state $\hat{\mathbf{x}}_{\mathrm{sample}}^j\in\mathcal{X}^j$, finds the node $v_t^j\in\mathcal{V}^j$ whose expected state $\hat{\mathbf{x}}_t^j$ is closest to it, and uses LQR steering to compute the policy parameters $\mathbf{g}_t^j$ and $\mathbf{K}_t^j$ in \eqref{equ:controlInputv6} toward $\hat{\mathbf{x}}_{\text{sample}}^j$. Propagating as in \eqref{equ:meanUpdatev6}-\eqref{equ:covUpdatev6} from $v_t^j$'s state distribution (see \eqref{equ:nodet}) gives $(\hat{\mathbf{x}}_{t+1}^j,\mathbf{\Sigma}_{t+1}^j)$. If $\Psi(\hat{{\mathbf{x}}}_{t+1}^j)\not\in\Omega_{t+1}^{j,\text{free}}$, the extension is rejected. Otherwise, the planner evaluates the risks
\begin{subequations}\label{equ:starValuesv6}
\begin{align}
    \alpha_{ij(t+1)}^*&=\mathbb{P}(\Psi(\mathbf{x}_{t+1}^j)\in O_i),\\
    \beta_{j(t+1)}^*&=\mathbb{P}(\Psi(\mathbf{x}_{t+1}^j)\notin\Omega),\\
    \gamma_{lj(t+1)}^*&=\mathbb{P}(\Psi(\mathbf{x}_{t+1}^j)\in B_\epsilon(\Psi(\mathbf{x}_{t+1}^l))),
\end{align}
\end{subequations}which, since the states are Gaussian, are integrals of their distributions over the corresponding regions. These values satisfy \eqref{equ:alphav1}-\eqref{equ:gammav1} with equality, as required by Lemma \ref{lemma:mainv1}. Substituting them into \eqref{equ:deltaHat} gives $\hat{\delta}_{t+1}^j$, which completes the node $v_{t+1}^j$ in \eqref{equ:nodet}, and the edge $(v_{t}^j,v_{t+1}^j)$ is added to $\mathcal{E}^j$.

\textit{Plan Selection:} After $n_{\text{plan}}$ iterations 
the planner collects all $E$ goal-reaching nodes (if any) $v_{T_e}^j$, $e\in\{1,\ldots,E\}$, satisfying $\Psi(\hat{\mathbf{x}}_{T_e}^j)\in\Omega^{j,\mathrm{goal}}$. Tracing the edges from each one back to the root 
yields a goal-reaching plan $(v_1^j,\ldots,v_{T_e}^j)$. If no goal-reaching node exists, $\texttt{LocalPlanner}$ reports failure 
and robot $j$ is excluded from Stage~II. For each goal-reaching plan, the planner computes the goal-failure risk $\zeta_j^{e}=\mathbb{P}\big(\Psi(\mathbf{x}_{T_e}^j)\notin\Omega^{j,\text{goal}}\big)$
which satisfies \eqref{equ:zetav1} with equality, and the cost 
\begin{align}\label{equ:costFunctionv4}
    \texttt{Cost}^j(v_{T_e}^j)=\sum_{r=1}^{T_e}\Big(\lVert\hat{\mathbf{x}}_r^j
    -\hat{\mathbf{x}}_{r-1}^j\rVert+\lambda\hat{\delta}_r^j\Big)+\lambda\zeta_j^{e},
\end{align}which is \eqref{equ:localObj} evaluated for that plan. It then selects $e^*=\argmin_{e\in\{1,\ldots,E\}}\texttt{Cost}^j(v_{T_e}^j)$, sets $H^j=T_{e^*}$ and $\zeta_j=\zeta_j^{e^*}$, augments the last node with $\zeta_j$ as in \eqref{equ:nodeH} and returns $p_{(k+1)}^j=(v_1^j,\ldots,v_{H^j}^j)$, the path associated with the goal node $v_{T_{e^*}}^j$. Because $\hat{\delta}_t^j$ and $\zeta_j$ follow from the propagated state distributions, they are induced by the selected policies rather than chosen independently: by choosing the plan, $\texttt{LocalPlanner}$ allocates risk across time, accepting higher risk at some time steps when this lowers the total along the plan.

\begin{remark}[LQR Steering Horizon]
    The planner above applies LQR steering for one time step per extension. With a steering horizon $T_s\geq1$, each extension produces intermediate state distributions at $t+1,\ldots,t+T_s$. Each of these must be collision-checked, and its obstacle, boundary and inter-agent risks in \eqref{equ:starValuesv6} must be included in the risk of the extension, so that violation between consecutive nodes are accounted for. 
\end{remark}

\begin{proposition}\label{prop:final}
    If Algorithm \ref{algo:Overall} generates a feasible solution $\Pi$, then the robot states generated by $\Pi$ satisfy \eqref{equ:mainConstraintOriginalv6}.
\end{proposition}
\begin{proof}
    By construction, the solution generated by Algorithm \ref{algo:Overall} satisfies \eqref{equ:mainConstraintReformulate} and by Lemma \ref{lemma:mainv1}, it also satisfies \eqref{equ:mainConstraintOriginalv6}.
\end{proof}

\subsection{Online Execution of Feedback Policies}\label{sec:online}
Once Algorithm~\ref{algo:Overall} finds a feasible joint plan $\mathcal{P}_{(N_K)}$, we execute the state-feedback policies associated with $p_{(N_K)}^j\in\mathcal{P}_{(N_K)}$ for each robot $j$. At each time 
$t\in\{0,\ldots,H^j-1\}$, we extract 
$\mathbf{g}_t^j$ and $\mathbf{K}_t^j$ from $v_{t+1}^j$ and apply the control input $\mathbf{u}_{t}^j=\mathbf{K}^j_{t}\mathbf{x}_{t}^j+\mathbf{g}_{t}^j$ where $\mathbf{x}_t^j$ is the realized state of robot $j$ at time $t$. This
procedure is repeated for $H^j$ time steps. 
By Proposition \ref{prop:final}, the resulting robot trajectories satisfy \ref{equ:mainConstraintOriginalv6}.

\section{Experimental Results}
{We evaluate the proposed algorithm in simulation, against two baselines, and in hardware experiments that test its robustness when the assumptions of Section~\ref{sec:problem} do not hold exactly.}

\vspace{-0.3cm}
\subsection{Simulation Setup and Evaluation Metrics}\label{sec:setup}
In all experiments, $\texttt{LocalPlanner}$ (Section~\ref{sec:localPlanner}) uses the LQR steering controller of~\cite{venkat} with steering horizon $T_s=10$. 
It collects goal-reaching plans after $n_{\mathrm{plan}}=200$ samples, or reports failure if none is found. 
Since the Stage~I problems are independent given the fixed plans of the other robots, we solve them in parallel. Unless stated otherwise, we use a risk budget $\Delta=0.1$, a risk-cost weight $\lambda=1000$, an inter-agent safety distance $\epsilon=0.5\mathrm{m}$, $N_{\mathrm{retry}}=10$ reruns after an unsuccessful Stage~II evaluation, and a maximum number of iterations $K_{\mathrm{max}}=100$.

\textit{\textbf{System:}} We consider planar robots with dynamics as in \eqref{equ:sysv6}, state $\mathbf{x}^j=[p_x^j,p_y^j,v_x^j,v_y^j]^\top$, consisting of the robot's position and velocity, input $\mathbf{u}^j\in\mathbb{R}^2$, consisting of the corresponding applied forces. The matrices in the system dynamics \eqref{equ:sysv6} are:
\begin{equation}
    \mathbf{A}=\begin{bmatrix}
        \mathbf{I}_2 & \Delta t\mathbf{I}_2 \\
        \mathbf{0}_{2\times2} & \mathbf{I}_2
    \end{bmatrix},
    \quad
    \mathbf{B}=\begin{bmatrix}
        \frac{\Delta t^2}{2}\mathbf{I}_2\\
        \Delta t\mathbf{I}_2
    \end{bmatrix},
\end{equation}where $\Delta t=0.1\mathrm{s}$ \cite{venkat}. The noise covariances are
\begin{subequations}\label{equ:noise_profile}
\begin{align}
\mathbf{\Sigma}_w &=
m_{\mathrm{noise}}
\begin{bmatrix}
\mathbf{0}_{2\times2} & \mathbf{0}_{2\times2}\\
\mathbf{0}_{2\times2} & \mathbf{W}
\end{bmatrix},
&
\mathbf{W} &=
\begin{bmatrix}
2 & 1\\
1 & 2
\end{bmatrix},\\
\mathbf{\Sigma}_{\mathbf{x}_0^j}
&=m_{\mathrm{noise}}\mathbf{I}_4,
\end{align}
\end{subequations} where $m_{\mathrm{noise}}$ is a scalar multiplier varied in Section \ref{sec:empirical}, $\mathbf{0}_{2\times2}$ is the $2\times2$ zero matrix, and $\mathbf{I}_n$ is the $n\times n$ identity matrix. 

\textit{\textbf{Metrics:}} \textbf{No-Improvement Termination Time (NITT)} {is the time required for Alg.~\ref{algo:Overall} to terminate when the feasibility termination condition (i) is disabled. The algorithm then terminates under condition (ii) or (iii). Thus, NITT measures the time spent attempting to reduce joint risk before no-improvement termination or reaching the maximum iteration budget.} 
\textbf{Feasible Plan Computation Time (FPCT)} is the time to obtain the first feasible team plan (if it is found) for Problem~\ref{prob:reformulatev1}. \textbf{Failure Rate ($\mathrm{F.R}_q$)} is the percentage of instances in which none of $q$ independent executions of Algorithm \ref{algo:Overall} returns a feasible team plan. Because the local planner is randomized and the executions share no information, Algorithm~\ref{algo:Overall} can be run $q$ times in parallel without coordination, increasing the chance of finding a feasible team plan without increasing wall-clock time. When several executions succeed, we keep the team plan with the lowest JRUB. The \textbf{Joint-Risk Upper Bound (JRUB)} is $\texttt{Risk}(\mathcal{P}_{(N_K)})$ in \eqref{equ:Risk} for the returned feasible team plan. The \textbf{Empirical Rollout Failure Rate (ERFR)} is the fraction of $1000$ executions of the returned feasible plan, performed as in Section \ref{sec:online}, in which $\Psi(\mathbf{x}_t^j)\not\in\Omega_t^{j,\mathrm{free}}$ for some $j\in\mathcal{R}$ and $t\in\{1,\ldots,H^j\}$, where the terminal free space is restricted to the goal (see \eqref{equ:finalFreeSpacev6}). ERFR is the Monte Carlo estimate of the team-failure probability in \eqref{equ:mainConstraintOriginalv6}, which JRUB upper-bounds by Lemma \ref{lemma:mainv1}. For every feasible team plan, we therefore expect ERFR$\leq$JRUB$\leq\Delta$, up to Monte Carlo sampling variation.

\textit{\textbf{Protocol:}} 
The evaluation results for Algorithm~\ref{algo:Overall} are reported in Table~\ref{tab:combined_results} (a)-(c) across variations in occupancy=$\frac{\sum_{i=1}^M\mathrm{Area}(O_i)}{\mathrm{Area}(\Omega)}$, which is the proportion of the environment occupied by the obstacles, number of robots $R$, and noise profile; see Sec.~\ref{sec:empirical}
. 
For each setting in Table \ref{tab:combined_results}(a)-(c), we use five $25\mathrm{m}\times25\mathrm{m}$ environments, each with $M=6$ randomly placed obstacles and unique start and goal regions for each robot. In Table \ref{tab:combined_results}(a), the obstacles are resized to reach each target occupancy. We run Algorithm \ref{algo:Overall} $50$ times per environment, for $250$ runs total. Tables \ref{tab:combined_results}(d)-(e) reuse the environments of Table \ref{tab:combined_results}(c). NITT and $\mathrm{F.R}_1$ are averaged over all $250$ runs, while FPCT, JRUB, ERFR are averaged over the runs that return a feasible team plan. For $\mathrm{F.R.}_5$, we run five parallel executions of Algorithm~\ref{algo:Overall} ten times in each of the five environments, and $\mathrm{F.R.}_5$ is the fraction of the resulting $50$ trials in which none of the five executions succeeds.

\vspace{-0.4cm}
\subsection{Sensitivity to Environment, Team Size, and Noise}\label{sec:empirical}
\begin{table*}[t]
\centering
\caption{Performance of the proposed method and comparison with baselines under varying experimental parameters. 
}
\label{tab:combined_results}
\begin{tabular}{llcccccc}
\toprule
\textbf{Parameter} & \textbf{Value} & \makecell{NITT (s)}  & \makecell{FPCT (s)} & \makecell{\texttt{F.R}$_1$ (\%)} & \makecell{\texttt{F.R}$_5$ (\%)} & \makecell{JRUB (\%)} & \makecell{ERFR (\%)}\\
\midrule
\multirow{4}{*}{\makecell[l]{(a) Occupancy (\%) \\ ($R=4$, $m_{\text{noise}}=0.025$)}}  & 10 & 2.19 & 0.16 & 0.0 & 0.0 & 0.03 & 0.007 \\
& 20 & 2.28 & 0.29 & 0.4 & 0.0 & 0.04 & 0.03 \\
& 30 & 2.49 & 0.49 & 1.2 & 0.0 & 0.29 & 0.2 \\
& 40 & 2.88 & 0.9  & 6.0 & 0.0 & 0.92 & 0.51 \\
\midrule
\multirow{4}{*}{\makecell[l]{(b) $R$  \\ (Occupancy$=10\%$, $m_{\text{noise}}=0.025$)}}
& 2 & 1.3 & 0.07 & 0.0 & 0.0 & 0.0 & 0.0 \\
& 4 & 2.19 & 0.16 & 0.0 & 0.0 & 0.03 & 0.01 \\
& 7 & 3.72 & 0.53 & 0.0 & 0.0 & 0.09 & 0.05 \\
& 10 & 5.57 & 1.3  & 2.0 & 0.0 & 0.46 & 0.24 \\
\midrule
\multirow{4}{*}{\makecell[l]{(c) $m_{\text{noise}}$ \\ (Occupancy$=30\%$, $R=4$)}}
& 0.01 & 2.43 & 0.28 & 0.4 & 0.0 & 0.12 & 0.0691  \\
& 0.025 & 2.49 & 0.49 & 1.2 & 0.0 & 0.29 & 0.20  \\
& 0.05 & 2.79 & 0.8  & 6.4 & 0.0 & 1.28 & 0.72 \\
& 0.1 & 2.83 & 1.57 & 67.2 & 40.0 & 6.45 & 4.49  \\
\midrule
\multirow{4}{*}{\makecell[l]{(d) $m_{\text{noise}}$ CC-K-CBS \cite{CCMRGauss} \\ (Occupancy$=30\%$, $R=4$)}} & 0.01 & 1.1  & 1.1 & 0.0 & 0.0 & 1.86 & 0.75 \\
 & 0.025 & 2.93  & 2.93 & 0.0 & 0.0 & 2.52 & 0.86 \\
 & 0.05 & 12.51 & 12.51 & 0.0 & 0.0 & 3.96 & 1.24  \\
 & 0.1 & 13.69 & --    & 100.0 & 100.0 & -- & -- \\
\midrule
\multirow{4}{*}{\makecell[l]{(e) $m_{\text{noise}}$ MO baseline \\ (Occupancy$=30\%$, $R=4$)}} & 0.01 & 0.11 & 0.08 & 70.4 & 26.0 & 1.49 & 0.76  \\
 & 0.025 & 0.12 & 0.11 & 86.0 & 60.0 & 3.43 & 1.61  \\
 & 0.05 & 0.14 & 0.14 & 95.6 & 84.0 & 3.64 & 1.67  \\
 & 0.1 & 0.14 & -    & 100.0 & 100.0 & - & -  \\
\bottomrule
\end{tabular}
\end{table*}
Table \ref{tab:combined_results}(a)-(c) varies the occupancy for $R=4$ and $m_{\mathrm{noise}}=0.025$, the number of robots at $10\%$ occupancy and $m_{\mathrm{noise}}=0.025$, and the noise multiplier $m_{\text{noise}}$ for $R=4$ at $30\%$ occupancy, respectively. The metrics generally increase with each parameter, since each makes the problem harder: higher occupancy leaves less free space, a larger team adds inter-agent terms to \eqref{equ:deltaHat}, and higher noise increases state uncertainty, all of which raise the risk of each plan under the fixed budget $\Delta$. Since the environment size is fixed in Table \ref{tab:combined_results}(b), the effect of $R$ reflects robot density as well as team size; FPCT nonetheless remains below $1.5\mathrm{s}$ even for $R=10$. Running Algorithm \ref{algo:Overall} $q=5$ times in parallel reduces the failure to $0\%$ in every setting except $m_{\mathrm{noise}}=0.1$, where it falls from $67.2\%$ to $40\%$. In every row, ERFR does not exceed JRUB, which in turn remains below $\Delta$, as expected (Sec. \ref{sec:setup}).

\vspace{-0.2cm}
\subsection{Comparisons: Fixed-Risk and Mean-Only Baselines}\label{sec:comparative}
\subsubsection{CC-K-CBS\cite{CCMRGauss}}
We compare against CC-K-CBS, which divided each robot's per-step bound $1-p_{\mathrm{safe}}$ equally among the $M$ obstacles and the $R-1$ other robots, so that each interaction receives $(1-p_{\mathrm{safe}})/(M+R-1)$. Robot-obstacle constraints are enforced by its low-level planner, and robot-robot constraints are checked at the high level, where we estimate pairwise collision probabilities with its grid-integration method at resolution $d=2$. Since our formulation assumes full-state observation, we run CC-K-CBS with full-state measurements and no measurement noise.
The search returns the first feasible team plan it finds, and reports failure if the low-level planner cannot find an initial plan that satisfies the robot-obstacle and goal-reaching risk bounds.
%
To compare under the same budget, we modify its acceptance rule: a team plan is returned only if its total risk, the sum of its collision probabilities over all the time steps and its goal-failure probabilities, is at most $\Delta$. To guide the search, we set $1-p_{\mathrm{safe}}=\Delta/(R(H_0+1))$, where $H_0$ is the length of the longest initial plan, computed independently for each robot at the root of the conflict tree. Plans that become longer than $H_0$ are  returned only if their total risk is at most $\Delta$. CC-K-CBS does not account for the risk of leaving the environment, which favors it in this comparison.

Table \ref{tab:combined_results}(d) reports CC-K-CBS for $R=4$ at $30\%$ occupancy, alongside our results in Table \ref{tab:combined_results}(c). For $m_{\mathrm{noise}}\leq0.05$, CC-K-CBS attains lower $\mathrm{F.R}_1$ than our method. At $m_{\mathrm{noise}}=0.1$, however, 
it fails to find a feasible plan,
whereas our method attains $\mathrm{F.R}_1=67.2\%$, which falls to $\mathrm{F.R}_5=40\%$ at the cost of parallel computation. We attribute this gap to risk allocation: CC-K-CBS fixes its per-interaction bounds before planning, whereas our method redistributes risk across robots and along each trajectory, letting robots in cluttered regions take more risk than those in open space (Fig. \ref{fig:iterations}).

Our method also finds feasible team plans faster: at $m_{\mathrm{noise}}=0.05$, its FPCT is $0.8\mathrm{s}$, compared with $12.51\mathrm{s}$ for CC-K-CBS. The gap widens with team size. Under the settings of Table \ref{tab:combined_results}(b), our method requires $0.07$, $0.16$, $0.53$ and $1.3\mathrm{s}$ for $R=2,4,7$ and $10$, compared with $0.04,0.27,1.18$ and $14.22\mathrm{s}$ for CC-K-CBS, a $>10\times$ speedup at $R=10$. We attribute this to how interactions are resolved. CC-K-CBS resolves one conflict at a time by branching into two child nodes, each replanning one robot; resolving one conflict can expose others, so the conflict tree grows. Algorithm \ref{algo:Overall} instead replans each robot, in parallel, against the current plans of all others, so each replanning step accounts for all of the robot's interactions.

\subsubsection{Mean-Only (MO) baseline}
This baseline is a sequential planner that ignores uncertainty, instead computing independent plans for all robots using only their mean states. Then it makes one sequential pass through the robots in a fixed order. Each robot replans against the current plans of the others and immediately adopts its new plan. Its local problem minimizes the length of its mean trajectory, subject to that trajectory avoiding the obstacles and the other robots' mean trajectories, staying within the environment, and reaching the goal region. The pass ends early once all mean trajectories are collision-free, which by construction holds after at most $R$ replans. Unlike Algorithm \ref{algo:Overall}, the MO baseline therefore neither evaluates risk nor selects among candidate team plans; the JRUB of its returned team plan is computed only afterwards, to evaluate it against the same budget $\Delta$.

Table \ref{tab:combined_results}(e) reports the MO baseline under the settings of Table \ref{tab:combined_results}(c). Since it plans with mean trajectories only,  its computation does not depend on $m_{\mathrm{noise}}$: NITT and FPCT remain below $0.15\mathrm{s}$ at all noise levels. NITT is not directly comparable to that of Algorithm \ref{algo:Overall}, whose termination criteria differ, and FPCT is reported only for runs whose team plan satisfies JRUB$\leq\Delta$. As $m_{\mathrm{noise}}$ grows, plans designed from mean trajectories is less likely to satisfy the budget, so $\mathrm{F.R}_1$ rises from $70.4\%$ to $100\%$, and parallel runs reduce it only to $\mathrm{F.R}_5=26-100\%$. Even when the MO baseline succeeds, its JRUB and ERFR exceed those of our method at every noise level. We emphasize that ERFR is averaged only over plans satisfying the JRUB budget, and, with $\mathrm{F.R}_1=70.4$--$100.0\%$, these plans correspond to a small subset of relatively benign configurations with well-separated mean trajectories.
MO planning is faster but rarely produces feasible team plans.
%


\vspace{-0.1cm}
\subsection{Hardware Experiments under Model Mismatch}\label{sec:hardware}
Proposition \ref{prop:final} holds under the assumptions of Section \ref{sec:problem}: linear dynamics, additive Gaussian noise with known covariance, and full-state feedback. To assess robustness when these assumptions are violated, we deploy three Crazyflie drones in a $4\times4\times1\,\mathrm{m}$ environment with two $0.5\times0.5\times1\,\mathrm{m}$ obstacles centered at $(1,0,0.5)$ and $(-1,0,0.5)$ (Fig. \ref{fig:noisePath}). Following \cite{drone}, each drone is linearized about hover with state $\mathbf{x}=[p_x,p_y,p_z,v_x,v_y,v_z]^\top$ and input $\mathbf{u}=[a_x,a_y,a_z]^\top$, where $a_z$ is the commanded vertical acceleration relative to hover. Under small pitch and roll angles $\theta$ and $\phi$, $a_x=g\theta$ and $a_y=-g\phi$, with $g$ the gravitational acceleration which yields a double integrator \eqref{equ:sysv6} with
\begin{subequations}
\begin{align}
\mathbf{A}&=\begin{bmatrix}\mathbf{I}_3&\Delta t\,\mathbf{I}_3\\
\mathbf{0}_{3\times3}&\mathbf{I}_3\end{bmatrix},\
\mathbf{B}=\begin{bmatrix}\frac{\Delta t^2}{2}\mathbf{I}_3\\
\Delta t\,\mathbf{I}_3\end{bmatrix},\\
\mathbf{\Sigma}_{\mathbf{x}_0^j}&=\mathbf{\Sigma}_w=m_{\mathrm{noise}}
\begin{bmatrix}0.001^2\mathbf{I}_3&\mathbf{0}_{3\times3}\\
\mathbf{0}_{3\times3}&0.01^2\mathbf{I}_3\end{bmatrix},
\end{align}
\end{subequations}where $\Delta t=0.1$s is the control period. These covariances are assumed only during planning, with $m_{\mathrm{noise}}\in\{1,5,10\}$; the physical disturbances, model errors, and tracking errors acting on the drones are \emph{unknown to the planner and unchanged} across $m_{\mathrm{noise}}$. Positions are measured by an OptiTrack motion-capture system and velocities are estimated by the Crazyflie's onboard Kalman filter, and both are treated as exact. Each policy in $p_{(N_K)}^j$ is evaluated at the measured state, and the linearized dynamics are propagated to produce a waypoint that the Crazyflie's onboard controller tracks.

For $\Delta=0.2$, Algorithm~\ref{algo:Overall} returned feasible team plans with $\mathrm{JRUB}\leq\Delta$ for all $m_{\mathrm{noise}}\in\{1,5,10\}$. We estimate the ERFR using $20$ executions of each returned plan; recall that under the assumptions in Section~\ref{sec:setup}, ERFR is a Monte Carlo estimate of the team-failure probability, which is upper
bounded by the JRUB and hence by $\Delta$. The observed ERFR was $30\%$,
$15\%$, and $10\%$ for $m_{\mathrm{noise}}=1$, $5$, and $10$, respectively. Thus, for $m_{\mathrm{noise}}=1$, the observed ERFR exceeds $\Delta$, indicating that the planning model underestimates the combined effects of physical disturbances, model mismatch, waypoint-tracking error, and state-estimation error. Increasing the assumed noise to $m_{\mathrm{noise}}\geq5$ yields more conservative plans while leaving the physical system unchanged, and the observed ERFR falls below $\Delta$. 
Fig.~\ref{fig:noisePath} shows the effect of $m_{\mathrm{noise}}$ on the trajectories; further results appear in the \href{https://vimeo.com/1252084893?share=copy&fl=sv&fe=ci}{\textcolor{blue}{video}}.

\begin{figure}[t]
\centering
\includegraphics[width=\linewidth]{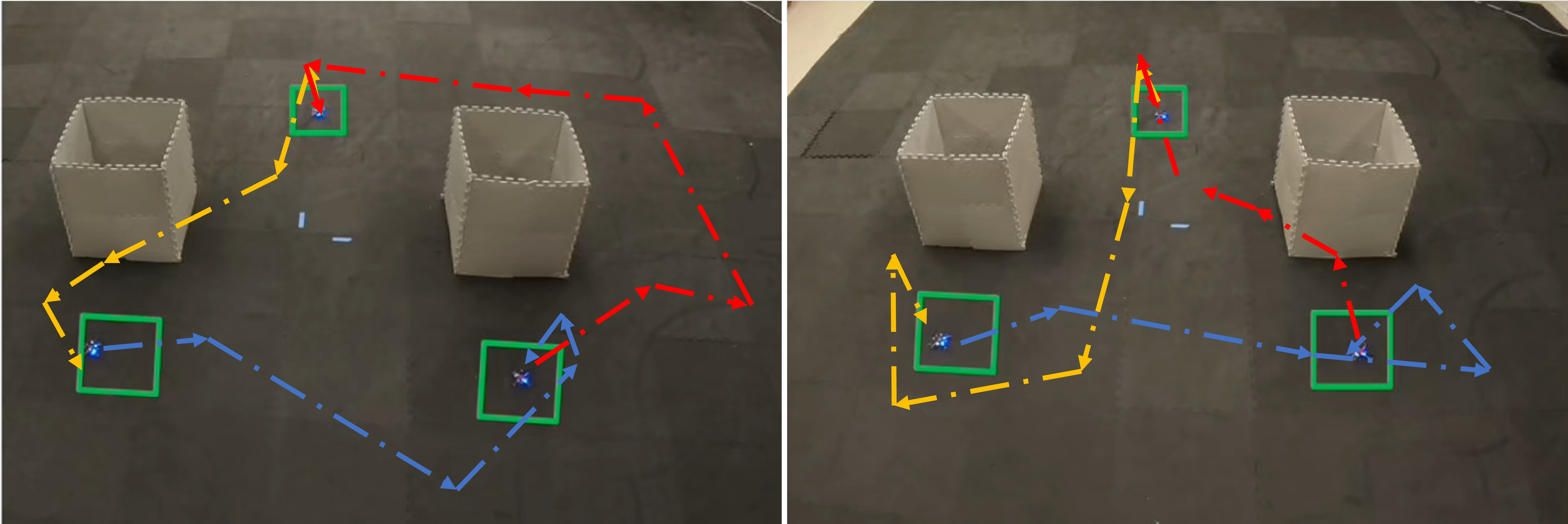}\vspace{-0.3cm}
\caption{Hardware trajectories of robots 1 (yellow), 2 (red), and 3 (blue) under higher (left) and lower (right) assumed uncertainty. Higher assumed uncertainty produces longer, safer trajectories with greater inter-agent separation, whereas lower assumed uncertainty permits shorter, higher-risk trajectories.}\vspace{-0.5cm}
\label{fig:noisePath}
\end{figure}

\section{Conclusion and Future Works}
This paper presented a two-stage iterative planner for multi-robot navigation under additive Gaussian system noise. Our method decomposes a team-wide chance constraint into obstacle, boundary, inter-agent, and terminal-goal risk components, and iteratively replans robot paths to satisfy a user-specified risk budget $\Delta$. Under the stated assumptions, every feasible returned plan satisfies the team-wide safety-and-goal-reaching specification with probability at least $1-\Delta$. Simulations and hardware experiments evaluated the proposed method. Future work will address nonlinear and non-Gaussian dynamics, dynamic
environments, and state-estimation uncertainty.

\vspace{-0.5em}
\appendix
\subsection{Proof of Lemma \ref{lemma:mainv1}}\label{appendix:proofLemma}

\begin{proof}
    Consider four events $A_{ijt}=\{\Psi(\mathbf{x}_t^j)\in O_i\}$, $B_{jt}=\{\Psi(\mathbf{x}_t^j)\not\in\Omega\}$, $C_{ljt}=\{\Psi(\mathbf{x}_t^j)\in B_\epsilon(\Psi(\mathbf{x}_t^l))\}$, and $Z_j=\{\Psi(\mathbf{x}_{H^j}^j)\not\in\Omega^{j,\text{goal}}\}$. Now, from \eqref{equ:splitDelta}, we have
    \begin{align*}
        \Delta&\geq\sum_{j\in\mathcal{R}}\Bigg(\sum_{t=0}^{H^j}\hat{\delta}_t^j+\zeta_j\Bigg),\\
        &=\sum_{j\in\mathcal{R}}\Bigg[\sum_{t=0}^{H^j}\bigg[\sum_{i=1}^M\alpha_{ijt}+\beta_{jt}+\sum_{l\in\mathcal{R}\setminus\{j\}}\gamma_{ljt}\bigg]+\zeta_j\Bigg],
        \end{align*}
        {Given the definitions of $A_{ijt},B_{jt},C_{ljt}$ and $Z_j$, rearrangement of terms, and \eqref{equ:alphav1}-\eqref{equ:zetav1}, we have}\\
        \begin{align}
    \Delta&\geq\sum_{j\in\mathcal{R}}\Bigg[\sum_{t=0}^{H^j-1}\bigg[\sum_{i=1}^M\mathbb{P}\Big(A_{ijt}\Big)+\mathbb{P}\Big(B_{jt}\Big)+\sum_{l\in\mathcal{R}\setminus\{j\}}\mathbb{P}\Big(C_{ljt}\Big)\bigg]\nonumber\\+&\sum_{i=1}^M\mathbb{P}\Big(A_{ij{H^j}}\Big)+\mathbb{P}\Big(B_{j{H^j}}\Big)+\sum_{l\in\mathcal{R}\setminus\{j\}}\mathbb{P}\Big(C_{lj{H^j}}\Big)+\mathbb{P}\Big(Z_j\Big)\Bigg],\nonumber
    \end{align}
    \begin{align}
        &\geq\sum_{j\in\mathcal{R}}\Bigg[\sum_{t=0}^{H^j-1}\mathbb{P}\bigg[\Big\{\bigcup_{i=1}^MA_{ijt}\Big\}\cup\Big\{B_{jt}\Big\}\cup\Big\{\bigcup_{l\in\mathcal{R}\setminus\{j\}}C_{ljt}\Big\}\bigg]\nonumber\\+&\mathbb{P}\bigg[\Big\{\bigcup_{i=1}^MA_{ij{H^j}}\Big\}\cup\Big\{B_{j{H^j}}\Big\}\cup\Big\{\bigcup_{l\in\mathcal{R}\setminus\{j\}}C_{lj{H^j}}\Big\}\cup\Big\{Z_j\Big\}\bigg]\Bigg],\label{equ:3rd}
        \end{align}
        \begin{align}
        &\geq\sum_{j\in\mathcal{R}}\Bigg[\sum_{t=0}^{H^j-1}\mathbb{P}\bigg[\Psi(\mathbf{x}_t^j)\not\in\Omega_t^{j,\text{free}}\bigg]+\mathbb{P}\bigg[\Psi(\mathbf{x}_{H^j}^j)\not\in\Omega_{H^j}^{j,\text{free}}\bigg]\Bigg],\label{equ:defFree}
        \end{align}
        \begin{align}
        &\geq\mathbb{P}\Bigg[\bigvee_{j\in\mathcal{R}}\bigvee_{t=0}^{H^j}\bigg[\Psi(\mathbf{x}_t^j)\not\in\Omega_t^{j,\text{free}}\bigg]\Bigg].\label{equ:5th}
    \end{align}\eqref{equ:3rd} and \eqref{equ:5th} hold by Boole's inequality and \eqref{equ:defFree} is derived by the definition of the free space \eqref{equ:freeSpacev6} and \eqref{equ:finalFreeSpacev6}.
\end{proof}
\vspace{-0.4cm}
\subsection{Instance-Specific Complexity Analysis}\label{appendix:complexity}
{
The
instance-specific runtime complexity of Algorithm~\ref{algo:Overall} is} 
$$ C_{\text{algo}}=O(C_{\text{init}}+\Sigma_{k=1}^{N_K}C_{\text{loop},(k)}),$$ 
where 
$C_{\text{init}}=\max_{j\in\mathcal{R}}\Big(n^j_{(0)}\big(T_s(M+1)+\log n^j_{(0)}\big)+n^j_{G,(0)}\Big)+\max_{j\in\mathcal{R}}\big(H^j(M+R)\big)$ and $C_{\text{loop},(k)}=\max_{j\in\mathcal{R}}\Big(n^j_{(k)}\big(T_s(M+R)+\log n^j_{(k)}\big)+n^j_{G,(k)}+(M+R)\sum_{p\in\mathcal{P}_{(k)}^j}\lvert p\rvert\Big)$. Also, $n^j_{(k)}$ is the number of samples drawn by the local planner of robot $j$, $n_{G,(k)}^j$ is the number of its tree nodes in the goal region, both at iteration $k$, $\lvert p\rvert$ is the length of plan $p$, and $N_K$ is the number of iterations until Algorithm \ref{algo:Overall} terminates. 

Each cost is a maximum over robots because they are processed in parallel, so the slowest robot sets the computation time. $C_{\text{init}}$ has separate maxima for local planning and initial risk computation, since the latter starts only after every robot has finished planning. $C_{\text{loop},(k)}$ has a single maximum, since each candidate team plan $\mathcal{P}_{(k)}^j$ is evaluated as soon as robot $j$ has replanned.
The total cost sums $C_{\text{loop},(k)}$ over the $N_K$ iterations, since the plans, and hence the cost of each iteration, change as the algorithm progresses. Planning and replanning scale linearly with the number of samples $n^j_{(k)}$, the steering horizon $T_s$, and the number of collision check terms evaluated per steering step: $M+1$ in the initial planning, the obstacles and the boundary, and $M+R$ during replanning, which adds the $R-1$ other robots. The corresponding risk contributions are computed alongside these checks at the same cost. Nearest-neighbor search adds a factor logarithmic in $n^j_{(k)}$~\cite{complexity}, so both grow as $n^j_{(k)}\log n^j_{(k)}$, and selecting the lowest-cost plan scales linearly with the number of goal nodes $n^j_{G,(k)}$, since $\zeta_j$ is evaluated at each possible plan. Risk computation and re-evaluation scale linearly with the length of the evaluated plans, $H^j$ for the initial plan and $\sum_{p\in\mathcal{P}_{(k)}^j}\lvert p\rvert$ for the candidate team plan, and with the $M+R$ terms checked at each time step; $\zeta_j$ is not re-evaluated as it does not change. Since $\sum_{p\in\mathcal{P}_{(k)}^j}\lvert p\rvert$ itself grows with $R$, re-evaluating a candidate team plan is quadratic in the number of robots.
\bibliographystyle{IEEEtran}
\bibliography{references.bib}
\end{document}